\documentclass[10pt,twocolumn,letterpaper]{article}

\usepackage[pagenumbers]{cvpr} 

\usepackage[table]{xcolor}
\usepackage{booktabs}
\definecolor{oursblue}{RGB}{232,240,252}
\definecolor{groupgray}{RGB}{245,245,245}
\usepackage{tabularx}

\usepackage[skins]{tcolorbox}
\definecolor{algblue}{HTML}{2A5DB0}
\definecolor{algframe}{HTML}{B7C0CC}
\definecolor{algnum}{HTML}{8A94A0}
\definecolor{algbgA}{HTML}{E9F0FB}
\definecolor{algbgB}{HTML}{E8F0EC}\definecolor{algtxB}{HTML}{4F7F6A}
\definecolor{algbgC}{HTML}{EFEAF3}\definecolor{algtxC}{HTML}{7A5F93}
\newcounter{algln}
\newcommand{\algkw}[1]{\textbf{\color{algblue}#1}}
\newcommand{\algsec}[3]{\par\noindent\colorbox{#1}{\parbox{\dimexpr\linewidth-2\fboxsep}{\bfseries\color{#2}\hspace{1.4em}#3}}\par}
\newcommand{\algln}[2][0]{\stepcounter{algln}\noindent\makebox[1.2em][r]{\color{algnum}\small\arabic{algln}}\hspace{0.6em}\hspace*{#1em}#2\par}

\definecolor{cvprblue}{rgb}{0.21,0.49,0.74}
\usepackage[pagebackref,breaklinks,colorlinks,allcolors=cvprblue]{hyperref}

\usepackage{algorithm}
\floatstyle{plain}\restylefloat{algorithm}
\usepackage{algorithmic}
\usepackage{multirow}

\def\confName{CVPR}
\def\confYear{2027}

\title{See the Deck, Remember What Works: Aesthetic Slide Generation \\ through Experience Accumulation}

\author{
{\textbf{Daixian Liu}$^{1}$, \textbf{Xinshuai Guo}$^{1}$, \textbf{Yongheng Zhang}$^{2}$, \textbf{Shu-Yu Guo}$^{1}$, \textbf{Houcheng Su}$^{3}$,}\\
{\textbf{Qing-Long Zhang}$^{2\ddagger}$, \textbf{Yinghui Li}$^{2}$, \textbf{Di Yin}$^{2}$, \textbf{Xing Sun}$^{2}$, \textbf{Hai-Tao Zheng}$^{1\dagger}$, \textbf{Philip S. Yu}$^{4}$}\\[3pt]
{ $^{1}$Tsinghua University, $^{2}$Tencent Youtu Lab,}\\
{ $^{3}$The Hong Kong University of Science and Technology (Guangzhou),}\\
{ $^{4}$University of Illinois Chicago}\\[2pt]
{\tt liudx25@mails.tsinghua.edu.cn}
}

\begin{document}
\maketitle
\begingroup
\let\thefootnote\relax
\footnotetext{$^{\ddagger}$Project leader. \quad $^{\dagger}$Corresponding author.}
\endgroup
\begin{abstract}

LLM-based slide agents often produce visually monotonous presentations, with limited feedback on deck-level aesthetics or reuse of successful design decisions across tasks. We introduce \textbf{TasteSlides}, a slide generation framework that couples deck-level visual refinement with accumulated design experience. Starting from freely composed slides, TasteSlides diagnoses weaknesses in visual detail, palette coherence, and color variation, then proposes targeted revisions. It retains only revisions that improve targeted aesthetic signals while satisfying deck-wide visual, content, and rendering requirements. These verified revisions are distilled into \textit{TasteBank}, a memory of contextual design guidance grounded in visual evidence. TasteBank consolidates evidence across tasks and retrieves relevant guidance for future presentations without updating model weights. On SlidesGen-Bench, across 189 tasks and four backbones, TasteSlides improves the aggregate aesthetics score by 13.18--16.03 points over the stronger of two evaluated open-source baselines while maintaining high content fidelity. In a human study, it achieves win rates for overall visual appeal of 94.3\% against AutoPresent and 85.7\% against DeepPresenter.

\end{abstract}    
\section{Introduction}
\label{sec:intro}

\begin{figure}[t]
  \centering
   \includegraphics[width=\linewidth]{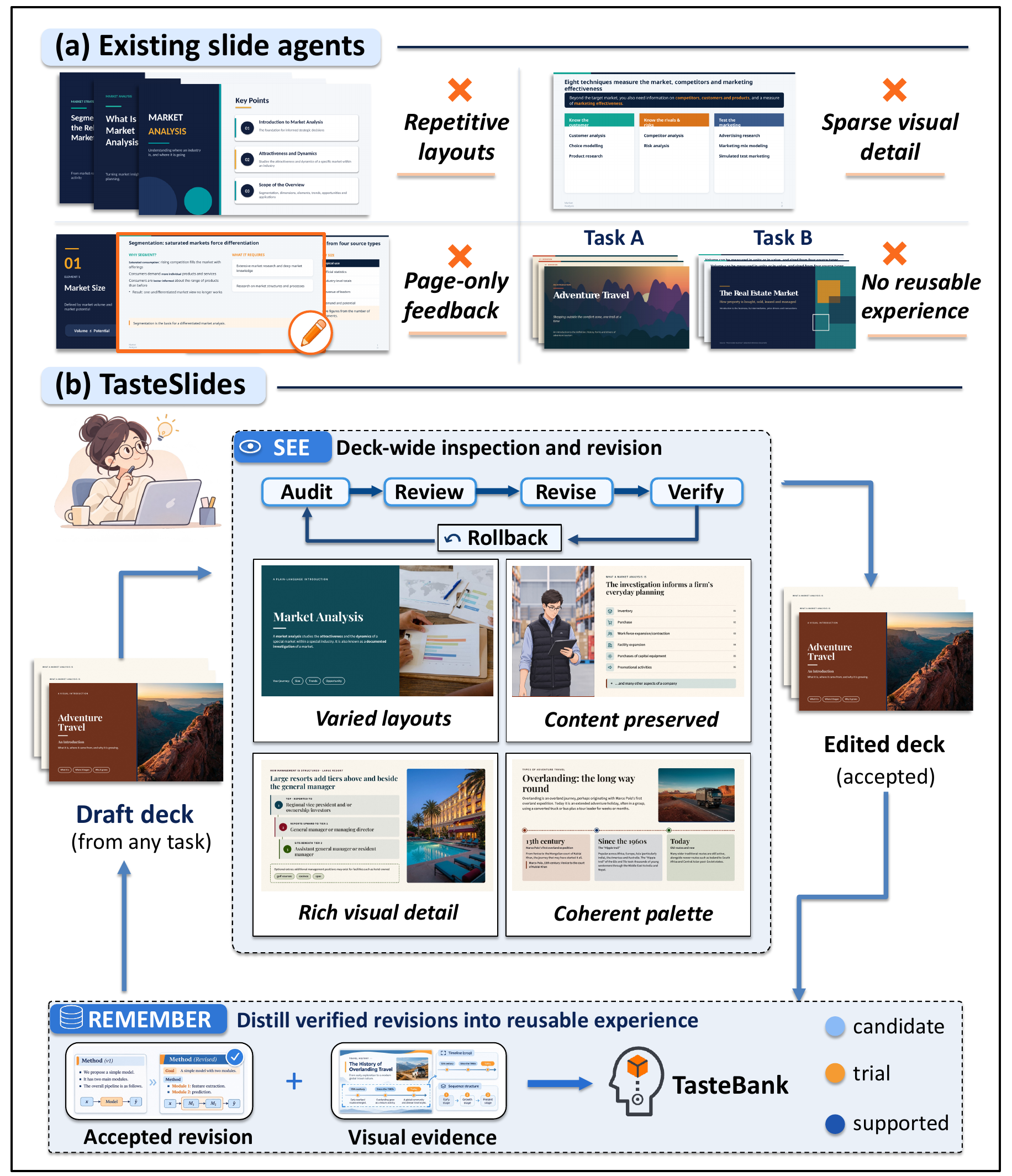}
   \caption{\textbf{Existing slide agents vs. TasteSlides.} TasteSlides revises whole decks and accumulates design experience.}
   \label{fig:intro}
\end{figure}

\textit{A good slide deck is felt before it is read.} Presentation slides are widely used in research, education, and business to organize and convey ideas~\cite{zhang2026youtu,gandhi2026ppt,patwardhan2026gdpval,li2024towards,tang2026workspace,das2025improve,zhang2026chatbot,liu2026tangrampuzzle,wu2026recursive}. They distill voluminous sources such as papers, reports, and data into a structured narrative, compressing complex information into key points that an audience can grasp in limited time~\cite{pang2026paper2poster}. Yet a deck's impact depends on more than content accuracy. Viewers first take in the overall visual impression, including whether the layout is clean and text and images work together, and these choices shape what they attend to. A large-scale randomized experiment on startup pitch decks further shows that visual fluency, independent of content quality, increases investors' browsing and engagement~\cite{blaseg2024judging}. Effective presentations should thus convey content accurately while using appealing visuals to guide attention and aid comprehension.

Advances in large language models have driven rapid progress in automatic presentation generation. Early approaches relied on models to invoke programmatic APIs to produce editable slide files~\cite{ge2025autopresent}. Later methods edit templates guided by reference presentations~\cite{zheng2025pptagent}. Recent agents move beyond fixed templates, autonomously designing and coding slides while using rendered outputs to detect and correct defects~\cite{tian2026redeck,li2023effectiveness,cui2026design}. These advances have greatly improved content accuracy and executability, yet the resulting decks often fall short in visual appeal~\cite{chen2026presentbench,deng2025survey,li2026cognitive,an2026toward}. Fixed templates provide visual order but limit adaptation to diverse content~\cite{fang2026seaslides,kuang2025express}; even free-form generation can produce repetitive layouts with sparse visual detail~\cite{liang2025slidegen}. Improving aesthetic quality while reliably presenting content therefore remains an open challenge.

However, aesthetic quality remains under-addressed in existing methods, as illustrated in Fig.~\ref{fig:intro}.
First, they lack a deck-level view of aesthetics.
Most feedback targets individual pages, such as fixing text legibility and occlusion after rendering~\cite{gopal2026designsense} or letting the model self-refine its output~\cite{madaan2023self}.
Such feedback can improve local appearance, but palette coherence and color variation require considering multiple slides together, and a revision that improves one page may compromise the coherence of the whole deck.
Second, effective design improvements are rarely retained as reusable experience across tasks. Training-based methods can encode aesthetic preferences in model parameters~\cite{lai2026posterreward,kumar2026learning}, but they require additional data and training, and do not explicitly maintain an evolving record of validated design practices for later reuse.

Human designers rarely get a deck right in one pass. They revisit it to spot flat slides and jarring colors, revise those pages while checking the deck as a whole, and carry what worked into future projects. Inspired by this practice, we introduce
\textbf{TasteSlides}, a slide generation framework
that develops aesthetic taste by seeing the whole deck
and remembering what worked.
It combines free-form slide generation with an agent
harness that validates generated outputs, allowing
flexible visual design while maintaining content
fidelity and rendering reliability.



TasteSlides develops aesthetic taste through two coupled capabilities. \textbf{See} identifies and refines aesthetic weaknesses in the complete deck. It audits the rendered slides from three perspectives: visual detail within slides, palette coherence across the deck, and color variation throughout the presentation. It localizes weaknesses to specific slides and guides targeted revisions. Each revision is evaluated against the complete deck and rolled back if it fails, allowing local aesthetic improvements without sacrificing overall visual coherence. \textbf{Remember} turns verified improvements into reusable design experience. TasteSlides distills accepted revisions into contextual, visually grounded design experiences stored in \textit{TasteBank}. Entries are maintained through evidence-based states and strengthened by support from distinct tasks rather than accumulated indiscriminately. Relevant experiences are then retrieved to guide later presentations without imposing fixed styles or updating model weights. Our main contributions are as follows:

\begin{itemize}
    \item We present TasteSlides, combining free-form
    slide generation with an agent harness to enable
    template-free design while ensuring reliable delivery.

    \item We introduce two coupled capabilities:
    \textit{See} for deck-level aesthetic diagnosis
    and verified revision, and \textit{Remember} for
    accumulating and reusing evidence-grounded design
    experiences in \textit{TasteBank}.

    \item Experiments across four backbones on
    SlidesGen-Bench demonstrate superior aesthetic
    quality and high content fidelity, further
    supported by human pairwise preferences.
\end{itemize}
\section{Related Work}
\label{sec:related}

\subsection{Slide Generation and Aesthetic Refinement}
Early LLM-based systems~\cite{li2025one,ye2025excgec,kuang2026process} produce editable slide files by calling programmatic APIs~\cite{jang2026deckbench,ge2025autopresent,li2024llms,li2025rethinking}, retrieving layout-aware references~\cite{tang2025slidecoder}, or editing reference templates~\cite{zheng2025pptagent}. Recent agents drop fixed templates and author pages directly as code, using rendered observations to repair defects~\cite{zheng2026deeppresenter}, decoupling page design from implementation~\cite{cui2026design}, or exposing a semantic abstraction layer to the model~\cite{fang2026seaslides}. These systems largely address content structure and executability, while the visual quality of the resulting deck receives comparatively little explicit attention.

A growing line of work targets aesthetics explicitly~\cite{hopkins2026human}. One group writes aesthetic signals into model parameters, using verifiable layout rewards~\cite{pan2026aeslides,xie2026building}, multi-component rewards~\cite{kumar2026learning}, or latent design-intent modeling~\cite{liu2026personalization}, while EvoPresent~\cite{liu2025presenting} trains an aesthetic critic that scores slides and suggests fixes. The other group refines outputs at inference time, from rendered feedback on text layout~\cite{guo2026seeing} to the model's own feedback~\cite{xu2025pregenie}. Their signals focus on individual slides or layouts without deck-level validation. In contrast, we diagnose the full deck in detail and retain only edits that improve it without degrading other pages.


\subsection{Experience-Based Agent Adaptation}
Training-free memory lets agents improve without updating model weights~\cite{li2025refine,ye2025productagent,guo2026evoconfig}. Early work stores verbal reflections~\cite{shinn2023reflexion}, insights extracted from past trials~\cite{zhao2024expel}, or executable skills~\cite{wang2023voyager,kuang2026atomic,xu2026topoagent}. More recent methods maintain reusable workflows~\cite{wang2024agent}, adaptive cheatsheets~\cite{suzgun2026dynamic}, evolving contexts~\cite{zhang2026agentic}, reasoning strategies drawn from both successes and failures~\cite{ouyang2026reasoningbank}, or episodic memory that adapts agents without fine-tuning the LLM~\cite{zhou2025memento}. For slide generation, MemSlides~\cite{jin2026memslides} stores user preferences and tool-execution experiences, including misuse and error summaries. Instead, we accumulate design experience applicable across users, derived from validated improvements and refined through deduplication, evidence attachment, and updates. Tab.~\ref{tab:related} compares these slide agents with ours.

\begin{table}[t]
\caption{Comparison with representative slide agents.}
\label{tab:related}
\centering
\small
\setlength{\tabcolsep}{3pt}
\resizebox{\columnwidth}{!}{%
\begin{tabular}{@{}lcccc@{}}
\toprule
Method & \shortstack{Free-form\\layout} & \shortstack{Rendered\\feedback} & \shortstack{Deck-level\\check} & \shortstack{Experience\\memory} \\
\midrule
AutoPresent~\cite{ge2025autopresent}          & \checkmark & \checkmark & $\times$ & $\times$ \\
PPTAgent~\cite{zheng2025pptagent}              & $\times$   & $\times$   & $\times$ & $\times$ \\
DeepPresenter~\cite{zheng2026deeppresenter}    & \checkmark & \checkmark & $\times$ & $\times$ \\
DeepSlides~\cite{cui2026design}           & \checkmark & \checkmark & $\times$ & $\times$ \\
EvoPresent~\cite{liu2025presenting}            & \checkmark & \checkmark & $\times$ & $\times$ \\
MemSlides~\cite{jin2026memslides}              & \checkmark & $\times$   & $\times$ & \checkmark \\
\midrule
\textbf{TasteSlides (Ours)}                    & \checkmark & \checkmark & \checkmark & \checkmark \\
\bottomrule
\end{tabular}%
}
\end{table}
\begin{figure*}[t]
  \centering
  \includegraphics[width=\textwidth]{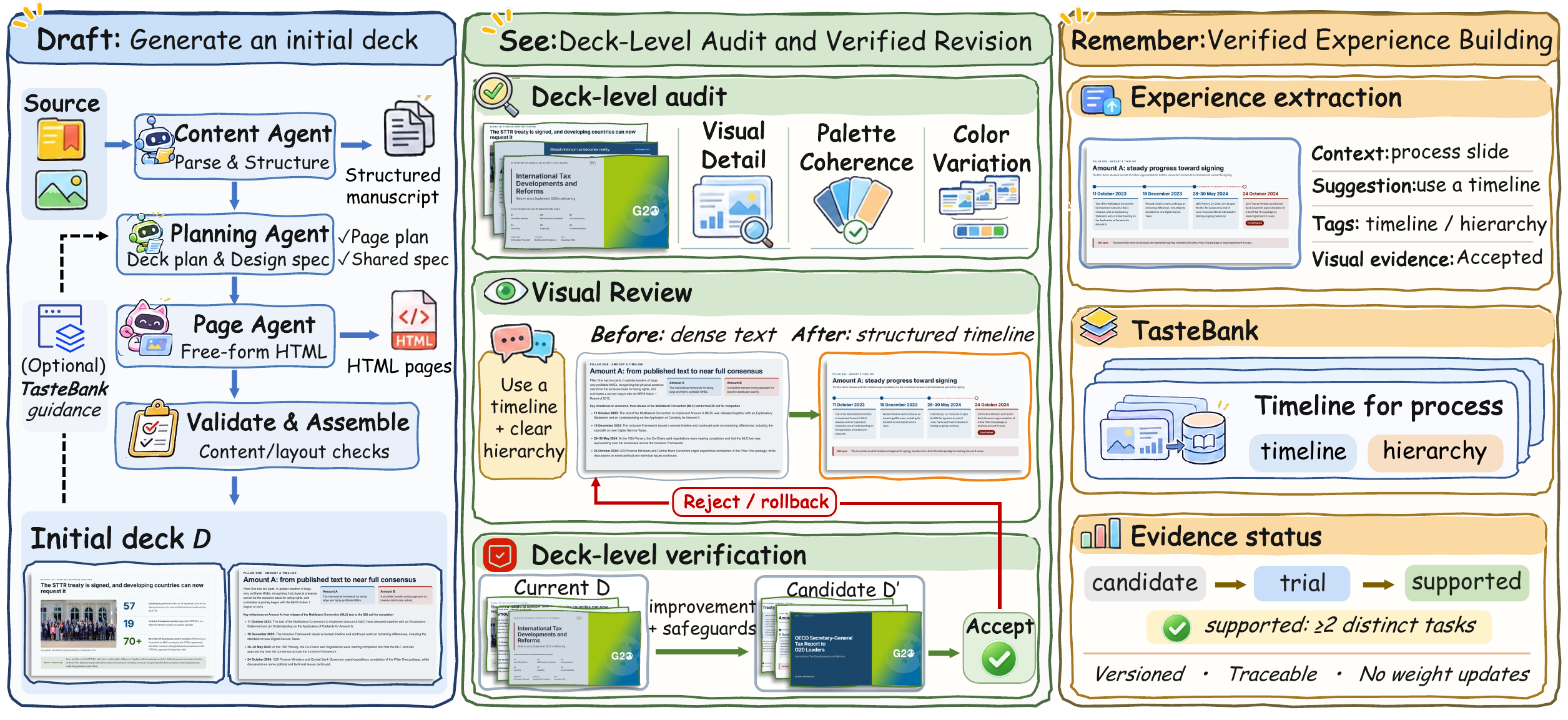}
  \caption{\textbf{Overview of TasteSlides.} It drafts a deck, audits and revises it with verification, and distills verified revisions into TasteBank.}
  \label{fig:overview}
\end{figure*}

\section{Method}
\label{sec:method}

Given source materials and a presentation instruction,
TasteSlides generates slide decks in HTML, PDF, and editable
PPTX through three stages (Fig.~\ref{fig:overview}).
\textbf{Draft} (Sec.~\ref{sec:draft}) organizes the source
content and establishes a shared deck design before
generating free-form slides, optionally using prior experience.
\textbf{See} (Sec.~\ref{sec:see}) diagnoses deck-level
aesthetic weaknesses and performs targeted revisions
subject to improvement criteria and deck-wide safeguards.
\textbf{Remember} (Sec.~\ref{sec:remember}) distills
accepted revisions into contextual, visually grounded
design experiences in \textit{TasteBank} for reuse. Further implementation details are provided in Appendix~A.

\subsection{Draft: Generating the Initial Deck}
\label{sec:draft}

TasteSlides adopts an agent harness that coordinates specialized agents, maintains shared content and design states, and validates outputs at key stages.
This enables free-form design while leaving creative decisions to the model and reliability checks to the program.
The drafting workflow proceeds in four steps.

\noindent\textbf{Content extraction.}
To preserve content fidelity, the Content Agent extracts
source materials into a structured manuscript of traceable
content units, including key facts, protected terms,
verbatim quotes, tables, and image references.
Each unit carries a preservation requirement: essential facts
and numbers must be retained, exact wording is protected where
necessary, and other content may be paraphrased to fit the layout. Structural and source-coverage checks trigger revisions when information is missing or inconsistent during slide generation.

\noindent\textbf{Deck-level planning.}
Rather than designing slides independently, the Planning Agent first establishes the narrative structure and shared visual language of the entire deck. It determines the slide sequence, the communicative goal of each slide, and a unified design specification covering typography, color palette, backgrounds, and visual motifs. This specification is expressed as reusable CSS variables, which ensure consistency across slides without prescribing any page layout. The planner may also select relevant design experiences from TasteBank as optional guidance, so that earlier successful practices inform new designs.

\noindent\textbf{Free-form page generation.}
Building on the shared design, the Page Agent generates each slide as complete HTML with page-level styles. Unlike template-based methods, it freely composes text, images, diagrams, and other visual elements in layouts tailored to each slide's goal. Required facts, numbers, and protected terms assigned to each slide are checked against its content to preserve fidelity. For visual assets, the agent can use source images or request additional images via generation or retrieval.


\noindent\textbf{Validation and assembly.}
After each page is generated, the harness checks for
content and layout violations, including text overflow,
overlapping elements, clipping, broken images, and missing
content anchors.
Detected issues are returned to the Page Agent for
targeted repair.
To prevent style interference, page-level CSS is scoped
before assembly, and the harness verifies that each slide
retains its intended appearance in the assembled deck. Finally, lightweight post-processing adjusts issues
such as oversaturated backgrounds and insufficient
text contrast.

\subsection{See: Deck-Level Audit and Verified Revision}
\label{sec:see}
Much like a human designer examining a finished presentation,
TasteSlides revisits the rendered deck from a holistic
aesthetic perspective.
We introduce an iterative audit--review--revise--verify
process that identifies aesthetic weaknesses, proposes
targeted visual improvements, and retains revisions
through deck-wide verification.

\noindent\textbf{Fine-grained aesthetic diagnosis.}
To identify which slides need refinement and why, we examine the rendered deck along three complementary dimensions: \emph{Visual Detail}, \emph{Palette Coherence},
and \emph{Color Variation}.
They capture visual richness within slides, palette
consistency across the deck, and variation in color
intensity across slides, respectively.
We use established perceptual measures to translate
these concerns into page-specific diagnostic signals.

\emph{Visual Detail} reflects whether a slide offers
sufficient visual structure to support its message.
An overly plain page may lack visual hierarchy or
engagement, whereas meaningful diagrams, labels, and
supporting elements can make information easier to follow. We adopt the subband entropy measure of
Rosenholtz et al.~\cite{rosenholtz2007measuring},
which captures information across spatial-frequency
and orientation subbands:
\begin{equation}
\operatorname{SE}(x)
= \sum_{b\in\mathcal{B}} H(B_b(x)),
\label{eq:subband_entropy}
\end{equation}
where $B_b(x)$ denotes a subband of the rendered
slide $x$, and $H$ is its Shannon entropy:
\begin{equation}
H(B_b) = -\sum_j p_{b,j}\log p_{b,j},
\label{eq:shannon_entropy}
\end{equation}
with $p_{b,j}$ denoting the probability of quantized
coefficient value $j$ in subband $b$. This signal helps identify slides with insufficient
visual detail, guiding subsequent revisions to introduce
meaningful details based on the slide's content rather
than unrelated decorative elements.

\emph{Palette Coherence} concerns whether the color
combinations of individual slides maintain a consistent
visual identity across the deck. We use the color harmony templates of
Cohen-Or et al.~\cite{cohen2006color}, which measure
the fit of an image $x$ to a harmony scheme
$(m,\alpha)$:
\begin{equation}
F(x,(m,\alpha)) =
\sum_{p\in x}
\left\|
H(p)-E_{T_m(\alpha)}(p)
\right\| S(p),
\label{eq:harmony}
\end{equation}
where $H(p)$ and $S(p)$ denote pixel hue and
saturation, and $E_{T_m(\alpha)}(p)$ denotes the
nearest harmonic template boundary. Comparing slide harmony characteristics reveals departures from the deck's prevailing
color organization.

\emph{Color Variation} captures differences in color
intensity across slides, helping detect monotony
or excessive variation.
We measure each slide's colorfulness using the
RGB-based perceptual measure of Hasler and
S\"usstrunk~\cite{hasler2003measuring} and examine
its distribution across the deck to identify
slides with atypical color intensity.

Together, these measures associate flagged slides
with specific aesthetic concerns: insufficient detail,
palette inconsistency, or undesirable color variation.
The audit prioritizes slides by palette inconsistency,
the number of detected issues, and detail richness,
selecting a bounded number for each revision round.

\noindent\textbf{Visual review and targeted revision.} Identifying an aesthetic weakness does not indicate how to address it.
The Visual Review Agent examines the deck overview, views of flagged slides, and their diagnostic feedback.
Considering slide content and the shared visual language, it proposes concrete revisions, such as turning a dense chronology into a compact timeline or organizing related concepts into labeled groups.
One VLM call per round enables deck-wide review rather than isolated page assessment.

Before each revision, the harness updates the diagnostic feedback $F_i(D)$ and skips slides no longer flagged.
The Page Agent revises each remaining slide using its editable HTML, content requirements, shared design, and updated diagnostic and visual feedback.
Only the targeted slide is rewritten, leaving the manuscript, deck plan, and other slides unchanged.
Each candidate must pass the same content and rendering checks as in drafting.


\noindent\textbf{Verification and rollback.}
Since local improvements may compromise deck-wide
coherence, each candidate is evaluated against the
complete presentation.
Let $D$ be the currently accepted deck and $D'$ the
candidate with slide $p_i$ replaced by its revision
$p'_i$.
The harness reassembles and renders $D'$, then
recomputes the perceptual measurements across the deck.
A revision is retained only if it improves at least
one targeted aesthetic concern while satisfying
deck-wide safeguards on visual degradation, content,
layout, and rendering validity.
Otherwise, it is rolled back, and rejection feedback
guides subsequent attempts within a bounded number
of rounds.
Accepted revisions form the basis for further
refinement.
The procedure is summarized in Alg.~\ref{alg:see}.


\begin{algorithm}[t]
\centering
\refstepcounter{algorithm}\label{alg:see}
\setcounter{algln}{0}
\begin{tcolorbox}[enhanced, colback=white, colframe=algframe,
  colbacktitle=algblue, coltitle=white,
  title={Algorithm~\thealgorithm\quad Deck-Level Aesthetic Refinement},
  fonttitle=\bfseries\small,
  toptitle=3pt, bottomtitle=3pt, lefttitle=6pt,
  arc=2.5pt, boxrule=0.8pt, left=3pt, right=3pt,
  top=2pt, bottom=5pt, boxsep=0pt]
\small
\noindent{\bfseries\color{algblue}Input:} initial deck $D$, maximum rounds $R$\par
\noindent{\bfseries\color{algblue}Output:} refined deck $D$\par

\algsec{algbgA}{algblue}{1\quad Audit detail, palette, and variation}
\algln{$h_i\leftarrow\emptyset\ \forall i$}
\algln{\algkw{for} $r\leftarrow1$ \algkw{to} $R$ \algkw{do}}
\algln[1]{$Q\leftarrow\textsc{Audit}_{\mathrm{detail,palette,variation}}(D)$}
\algln[1]{\algkw{if} $Q=\emptyset$ \algkw{then break}}

\algsec{algbgB}{algtxB}{2\quad Review and revise}
\algln[1]{$O\leftarrow\textsc{VisualReview}(D,Q)$}
\algln[1]{\algkw{for each} $i\in Q$ \algkw{with} $F_i(D)\neq\emptyset$ \algkw{do}}
\algln[2]{$p'_i\leftarrow\textsc{Revise}(p_i,O_i,h_i,F_i(D))$}
\algln[2]{$D'\leftarrow\textsc{RenderAndCheck}(D[p_i\leftarrow p'_i])$}

\algsec{algbgC}{algtxC}{3\quad Verify and roll back}
\algln[2]{$u\leftarrow\textsc{TargetImprovement}(D,D',i)$}
\algln[2]{$v\leftarrow\textsc{DeckSafeguards}(D,D')$}
\algln[2]{\algkw{if} $u\wedge v$ \algkw{then} $D\leftarrow D'$}
\algln[2]{\algkw{else} $h_i\leftarrow h_i\cup\{\text{rejection feedback}\}$}
\algln[1]{\algkw{end for}}
\algln{\algkw{end for}}
\algln{\algkw{return} $D$}
\end{tcolorbox}
\end{algorithm}

\subsection{Remember: Verified Experience Building}
\label{sec:remember}

A successful visual revision improves the current deck,
but its underlying design insight may also benefit
future presentations.
After each task, TasteSlides distills accepted revisions
into reusable design experiences stored in TasteBank, without updating model weights.

\noindent\textbf{Experience extraction.}
TasteSlides examines the final appearance of slides
with accepted revisions, together with brief descriptions
of the accepted modifications, to distill contextual design
guidance. Rather than storing rigid layout templates, each
experience specifies the applicable design context,
a recommended adjustment, and tags for retrieval,
with visual evidence linking it to the source revision. For example, a revision that improves a dense
chronological slide may yield guidance on organizing
dated events into a compact timeline, rather than
prescribing the same arrangement for every slide.

\noindent\textbf{Evidence-based accumulation.}
Passing deck-level verification confirms that a revision
meets the specified improvement and safeguard criteria,
but does not establish that its design principle
generalizes to other decks. TasteBank therefore maintains three evidence statuses:
\emph{candidate}, \emph{trial}, and \emph{supported}.
New experiences begin as candidates and are not retrieved until they have sufficient evidence to enter trial. An experience is promoted to supported after receiving
evidence from at least two distinct tasks,
and may return to trial if contradictory evidence emerges.

TasteBank also compares new findings with existing
design principles to avoid redundant entries. The system attaches evidence when an existing entry
already covers the finding, updates it when its applicable
context or guidance needs refinement, and creates a new
entry only for a previously uncovered design mechanism. Proposed changes are checked for valid visual evidence,
and accepted updates are versioned with their evidence
history for traceability and rollback.
These statuses reflect the strength of supporting
evidence, not guaranteed effectiveness on future tasks.

\noindent\textbf{Experience reuse.}
When planning a new presentation, TasteSlides may
retrieve relevant experiences based on the content,
design context, and presentation requirements.
These experiences provide optional guidance to the
Planning Agent on visual organization, emphasis,
and color usage without imposing fixed templates.
Their applicability remains subject to the current
task requirements and subsequent generation and
verification.

\section{Experiments}
\label{sec:experiments}

\begin{table*}[t]
\caption{\textbf{Main results on SlidesGen-Bench.} Subscripts show TasteSlides' gain over the stronger baseline under each backbone. \emph{TasteSlides (best)} reports the best backbone per column, subscripts indicate differences from the best commercial system. $^\dagger$Scores from~\cite{yang2026slidesgen}.}
\label{tab:main}
\centering
\small
\renewcommand{\arraystretch}{1.05}
\newcolumntype{C}{>{\centering\arraybackslash}X}
\begin{tabularx}{\textwidth}{lCCCCCC}
\toprule
Method & Quiz $\uparrow$ & Usability $\uparrow$ & Engagement $\uparrow$ & Harmony $\uparrow$ & Rhythm $\uparrow$ & Aesthetics $\uparrow$ \\
\midrule
\rowcolor{groupgray}\multicolumn{7}{c}{\textit{Commercial systems$^\dagger$}} \\
Skywork-Banana~\cite{skywork2025} & 83.99 & 80.29 & 79.05 & 58.83 & 86.50 & 76.17 \\
Kimi-Banana~\cite{moonshot2025kimislides} & 87.19 & 81.71 & 61.05 & 57.50 & 93.81 & 73.52 \\
NotebookLM~\cite{google2025notebooklm} & 75.66 & 59.00 & 69.71 & 60.83 & 73.25 & 65.70 \\
Zhipu~\cite{zhipu2025aislides} & 88.35 & 69.57 & 71.62 & 40.00 & 70.44 & 62.91 \\
\rowcolor{oursblue}\textbf{TasteSlides (best)} & \textbf{99.42}{\scriptsize$_{+11.07}$} & \textbf{84.86}{\scriptsize$_{+3.15}$} & \textbf{98.19}{\scriptsize$_{+19.14}$} & \textbf{53.00}{\scriptsize$_{\color{gray}-7.83}$} & \textbf{89.31}{\scriptsize$_{\color{gray}-4.50}$} & \textbf{80.98}{\scriptsize$_{+4.81}$} \\
\midrule
\rowcolor{groupgray}\multicolumn{7}{c}{\textit{Claude Sonnet 5.5~\cite{anthropic2026sonnet55}}} \\
AutoPresent~\cite{ge2025autopresent} & 95.39 & 76.86 & 82.86 & 28.50 & 78.50 & 66.68 \\
DeepPresenter~\cite{zheng2026deeppresenter} & 95.82 & 71.43 & 84.86 & 42.83 & 72.06 & 67.80 \\
\rowcolor{oursblue}\textbf{TasteSlides (Ours)} & \textbf{99.42}{\scriptsize$_{+3.60}$} & \textbf{83.57}{\scriptsize$_{+6.71}$} & \textbf{98.19}{\scriptsize$_{+13.33}$} & \textbf{52.83}{\scriptsize$_{+10.00}$} & \textbf{89.31}{\scriptsize$_{+10.81}$} & \textbf{80.98}{\scriptsize$_{+13.18}$} \\
\midrule
\rowcolor{groupgray}\multicolumn{7}{c}{\textit{GPT 6.1 sol~\cite{openai2026gpt61sol}}} \\
AutoPresent~\cite{ge2025autopresent} & 86.34 & 76.86 & 73.24 & 30.67 & 79.88 & 65.16 \\
DeepPresenter~\cite{zheng2026deeppresenter} & 84.07 & 67.29 & 65.62 & 48.17 & 72.06 & 63.28 \\
\rowcolor{oursblue}\textbf{TasteSlides (Ours)} & \textbf{99.05}{\scriptsize$_{+12.71}$} & \textbf{84.29}{\scriptsize$_{+7.43}$} & \textbf{96.48}{\scriptsize$_{+23.24}$} & \textbf{53.00}{\scriptsize$_{+4.83}$} & \textbf{86.25}{\scriptsize$_{+6.37}$} & \textbf{80.00}{\scriptsize$_{+14.84}$} \\
\midrule
\rowcolor{groupgray}\multicolumn{7}{c}{\textit{Qwen 3.8 27B~\cite{qwen2026qwen38}}} \\
AutoPresent~\cite{ge2025autopresent} & 88.57 & 80.57 & 74.29 & 31.00 & 22.00 & 51.96 \\
DeepPresenter~\cite{zheng2026deeppresenter} & 96.03 & 67.86 & 77.62 & 43.00 & 67.25 & 63.93 \\
\rowcolor{oursblue}\textbf{TasteSlides (Ours)} & \textbf{96.61}{\scriptsize$_{+0.58}$} & \textbf{84.57}{\scriptsize$_{+4.00}$} & \textbf{90.29}{\scriptsize$_{+12.67}$} & \textbf{51.33}{\scriptsize$_{+8.33}$} & \textbf{84.25}{\scriptsize$_{+17.00}$} & \textbf{77.61}{\scriptsize$_{+13.68}$} \\
\midrule
\rowcolor{groupgray}\multicolumn{7}{c}{\textit{DeepSeek-V4.1-Flash~\cite{deepseek2026v41flash}}} \\
AutoPresent~\cite{ge2025autopresent} & 90.68 & 73.00 & 80.48 & 26.17 & 62.94 & 60.65 \\
DeepPresenter~\cite{zheng2026deeppresenter} & 95.08 & 63.14 & 70.67 & 47.83 & 62.88 & 61.13 \\
\rowcolor{oursblue}\textbf{TasteSlides (Ours)} & \textbf{98.62}{\scriptsize$_{+3.54}$} & \textbf{84.86}{\scriptsize$_{+11.86}$} & \textbf{91.71}{\scriptsize$_{+11.23}$} & \textbf{48.83}{\scriptsize$_{+1.00}$} & \textbf{83.25}{\scriptsize$_{+20.31}$} & \textbf{77.16}{\scriptsize$_{+16.03}$} \\
\bottomrule
\end{tabularx}
\end{table*}

\subsection{Experimental Setup}
\label{sec:setup}

\noindent\textbf{Benchmark and metrics.}
We evaluate on SlidesGen-Bench~\cite{yang2026slidesgen}, an aesthetics-focused benchmark of 189 presentation tasks across seven domains, each paired with source documents and graded as low, medium, or high complexity by the amount of text and images they contain. For aesthetics, we use four scores from the official evaluator. Usability (U) measures text legibility through contrast. Engagement (E) measures how vivid the colors are and how they vary across slides. Harmony (H) reflects how closely each slide's colors follow harmonious schemes and how consistent they remain across the deck. Rhythm (R) reflects the pacing of visual detail from slide to slide.
We rescale each score to 0--100 by its possible range and report their mean as Aesthetics (Aes.). For content, Quiz measures how well a Gemini-3-Flash judge can answer source-based questions from the generated deck.

\noindent\textbf{Baselines and backbones.}
As many open-source slide agents are designed for different tasks, we select AutoPresent~\cite{ge2025autopresent} and DeepPresenter~\cite{zheng2026deeppresenter} and adapt them to the benchmark (details in Appendix~B.1).
All three frameworks run with four backbones, Claude Sonnet 5.5~\cite{anthropic2026sonnet55}, GPT 6.1 sol~\cite{openai2026gpt61sol}, Qwen 3.8 27B~\cite{qwen2026qwen38}, and DeepSeek-V4.1-Flash~\cite{deepseek2026v41flash}, accessed through their official APIs with default hyperparameters.
We further compare with four commercial systems: Skywork-Banana~\cite{skywork2025}, Kimi-Banana~\cite{moonshot2025kimislides}, NotebookLM~\cite{google2025notebooklm}, and Zhipu~\cite{zhipu2025aislides}.

\subsection{Main Results}
\label{sec:main_results}

\begin{figure}[t]
  \centering
  \includegraphics[width=\linewidth]{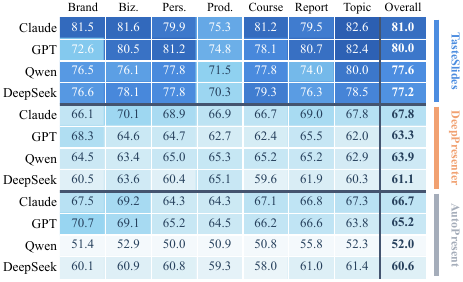}
 \caption{Aesthetics by domain.}
  \label{fig:heatmap}
\end{figure}


\noindent\textbf{Better-looking decks across the board.}
TasteSlides achieves the best Aesthetics with every backbone, 13.18 to 16.03 points above the stronger baseline, and even exceeds all four commercial systems with the lightweight Qwen 3.8 27B and DeepSeek-V4.1-Flash (Tab.~\ref{tab:main}). It wins on all four aesthetic metrics against both baselines in every setting, with the largest gains on Engagement (up to $+$23.24) and Rhythm (up to $+$20.31), reflecting richer visual hierarchy, such as focal numbers, charts, and icons, and a well-paced deck in which color and detail vary from slide to slide. Pacing is a property of the deck rather than of any single slide, which is exactly what See examines. The advantage also holds in all 28 backbone--domain settings (Fig.~\ref{fig:heatmap}), and is largest on Topic Intro, where every backbone improves by at least 14.9 points, and smallest on Product Launch, whose slides must carry product specifications in little text.

\noindent\textbf{Content stays intact.}
TasteSlides also achieves the highest Quiz with every backbone and is clearly ahead of the commercial systems; with GPT 6.1 sol it reaches 99.05, while both baselines stay below 87. Free-form design and faithful content go hand in hand because Draft checks the required facts, numbers, and terms on every slide it writes or revises. As the source material grows, the baselines begin to drop content, whereas the Quiz of TasteSlides falls by only 1.59 points from low to high complexity, against 12.58 for AutoPresent and 3.85 for DeepPresenter.

\noindent\textbf{Stability across backbones.}
Baselines are sensitive to the backbone: the Aesthetics of AutoPresent spans 14.7 points across backbones and that of DeepPresenter 6.7, whereas TasteSlides varies by only 3.8, and even its weakest backbone (77.16) is well above the best baseline score (67.80). The extreme case is AutoPresent with Qwen 3.8 27B, whose Rhythm falls to 22.00 because Qwen mostly calls the simplest title-and-bullets function, so nearly every page looks alike. TasteSlides keeps its quality because free-form generation, deck-level planning, and verified revision do not rest on the backbone alone. Details are in Appendix~B.2.

\subsection{Ablation Study}
\label{sec:ablation}

To identify where the gains come from, we start from Draft alone and add the two capabilities one at a time, using 35 tasks (five randomly chosen from each domain) and Claude Sonnet 5.5. \emph{Base} runs Draft only, without revision or experience. \emph{+ See} adds deck-level audit and verified revision. \emph{+ Frozen TasteBank} further retrieves experience from a fixed bank, and \emph{+ Online TasteBank} reflects after every completed task and updates the bank. All settings that use experience start from the same TasteBank of 24 entries (10 supported, 3 trial, and 11 candidate), which contains none of the 35 test tasks. Each component raises Aesthetics and the online variant, which is the full TasteSlides, performs best, while Quiz stays essentially flat (Tab.~\ref{tab:ablation}).

\begin{table}[t]
\caption{\textbf{Ablation of the two components on 35 tasks.}}
\label{tab:ablation}
\centering
\setlength{\tabcolsep}{4pt}
\renewcommand{\arraystretch}{1.08}
\resizebox{\columnwidth}{!}{%
\begin{tabular}{lcccccc}
\toprule
Configuration & Quiz$\uparrow$ & U$\uparrow$ & E$\uparrow$ &
H$\uparrow$ & R$\uparrow$ & Aes.$\uparrow$ \\
\midrule
Base
& \textbf{98.86} & 78.29 & 90.19 & 30.00 & 75.31 & 68.45 \\
+ See
& \textbf{98.86} & 80.86 & 88.00 & 33.50 & 86.00 & 72.09 \\
+ Frozen TasteBank
& 98.00 & 80.14 & 96.00 & 51.00 & 83.19 & 77.58 \\
\rowcolor{oursblue}
+ Online TasteBank
& \textbf{98.86} & \textbf{82.71} & \textbf{97.24}
& \textbf{63.33} & \textbf{87.00} & \textbf{82.57} \\
\bottomrule
\end{tabular}}
\end{table}

\noindent\textbf{See improves deck-level pacing.}
See alone raises Aesthetics while Quiz remains at 98.86, so editing how a slide looks keeps what it says intact. The gain comes mainly from Rhythm: See examines the rendered deck as a whole and revises pages that appear flat or have weak contrast compared with the rest, which a page-by-page generator lacks. Each edit is kept only if the whole deck benefits.

\noindent\textbf{Remember improves generation beyond revision.}
Even a frozen TasteBank brings a clear further gain, mainly in Harmony and Engagement. See can only fix what the current deck exposes, whereas experience reaches Planning before any page is written, so palette and visual-hierarchy decisions improve from the start instead of being patched afterwards. The two are therefore complementary. Updating the bank online improves results further, as each completed task can add or strengthen entries for subsequent tasks.

\begin{figure}[t]
  \centering
  \includegraphics[width=\columnwidth]{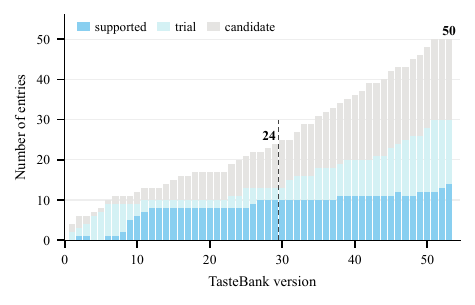}
 \caption{\textbf{Evolution of TasteBank.} Entries by evidence status over bank versions; the dashed line marks the 24-entry initial bank.}
  \label{fig:bank}
\end{figure}

\noindent\textbf{Evolution of TasteBank.}
Over the 35 tasks, the bank grows from 24 to 50 entries (Fig.~\ref{fig:bank}). None of the original entries is removed, and the 26 new ones fill page types the initial bank did not cover, such as source-figure interpretation, Gantt-style timelines, and date-style covers. Entries also mature: a suggestion starts as a candidate backed by a single task, enters trial, and is supported once several tasks confirm it. The supported entries increase from 10 to 14 while most new ones remain in candidate or trial status pending further evidence. Each entry specifies when it applies and what to do rather than prescribing a fixed layout, allowing it to transfer across domains. For instance, a large number paired with a unit bar is used in both Brand Promote and Personal Statement tasks.

\subsection{Human and VLM Evaluation}
\label{sec:human_vlm}

Automatic metrics capture only part of what makes a deck look good, so we also ask people and a vision-language model to compare decks directly. On 35 tasks, five randomly chosen from each domain, we compare TasteSlides with AutoPresent and with DeepPresenter, all generated with Claude Sonnet 5.5. Three evaluators, blinded to the source system, view both decks in random order. Each evaluator answers seven questions: one primary measure on overall visual appeal; five aspects on deck coherence, layout and hierarchy, distinctiveness, image--content fit, and professional polish; and one on content and narrative. For each question, they choose the better deck or a tie, and we take the majority vote per task. The VLM evaluation follows the same protocol using Gemini-3.8-Flash, whose vendor differs from the generation backbone. Each pair is evaluated twice with the order swapped. A win or loss is counted only when both evaluations agree; otherwise, it is a tie.



\begin{figure*}[t]
  \centering
  \includegraphics[width=0.9\linewidth]{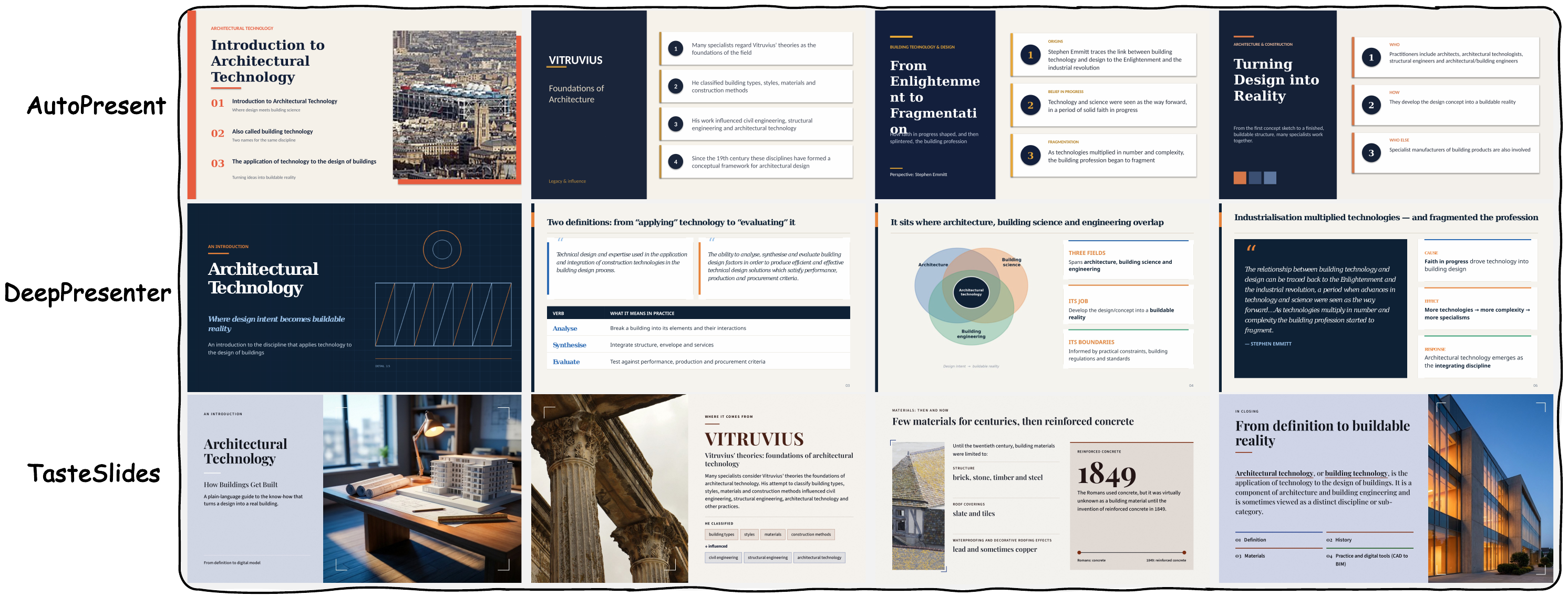}
\caption{\textbf{Qualitative comparison.} Pages from AutoPresent, DeepPresenter, and TasteSlides on the same task.}
\label{fig:case}
\end{figure*}

\begin{figure}[t]
  \centering
  \includegraphics[width=\columnwidth]{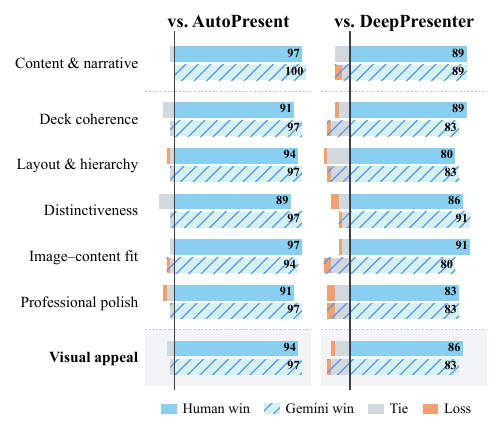}
  \caption{\textbf{Pairwise preference on 35 tasks.} Bars to the right of the center line show the share of tasks won by TasteSlides according to the human majority vote and Gemini-3.8-Flash (hatched); to the left are ties and losses.}
  \label{fig:human_vlm}
\end{figure}


\noindent\textbf{Human raters prefer TasteSlides.}
For overall visual appeal, TasteSlides wins 94.3\% of the tasks against AutoPresent and 85.7\% against DeepPresenter, and most remaining comparisons against DeepPresenter are ties rather than losses (Fig.~\ref{fig:human_vlm}). TasteSlides is also preferred on all five diagnostic aspects. Its win rates for content and narrative are 97.1\% against AutoPresent and 88.6\% against DeepPresenter, so evaluators also find its decks clearer. Evaluators largely agree, with Fleiss' $\kappa$ of 0.76 and 0.73 and unanimous answers on 94.3\% and 89.0\% of the judgments.

\noindent\textbf{An independent VLM judge agrees.}
Gemini-3.8-Flash, independent of the benchmark's automatic scores, prefers TasteSlides for overall visual appeal on 97.1\% of tasks against AutoPresent and 82.9\% against DeepPresenter (Fig.~\ref{fig:human_vlm}). Its judgments remain unchanged after order reversal in 97.6\% and 88.6\% of the cases, and match the human majority on 91.8\% and 89.8\% of judgments. Human raters and an independent VLM thus reach a consistent preference for TasteSlides' visual appeal. Details are in Appendix~B.3.

\subsection{Efficiency Analysis}
\label{sec:efficiency}
We compare resource usage on all 189 tasks with GPT 6.1 sol and DeepSeek-V4.1-Flash (Tab.~\ref{tab:efficiency}); token counts exclude image generation, which does not report tokens.
DeepPresenter uses free-form page design. Relative to this baseline, TasteSlides uses 32.5\% as many tokens with GPT 6.1 sol and 12.7\% with DeepSeek-V4.1-Flash, with fewer than half as many requests. DeepPresenter repeatedly passes large contexts across many calls, whereas TasteSlides revises only pages flagged by the audit. The ordering remains unchanged after normalization by page count. AutoPresent uses the fewest resources because it generates each page in a single pass. TasteSlides incurs additional cost for deck-level planning and verified revision, which support the aesthetic gains reported above. It is also slower than the baselines, since every page is validated during drafting and every candidate revision is verified by re-rendering the complete deck. Details are in Appendix~B.4.


\begin{table}[t]
\caption{\textbf{Resource usage per task on 189 tasks.}}
\label{tab:efficiency}
\centering
\footnotesize
\setlength{\tabcolsep}{3pt}
\resizebox{\columnwidth}{!}{%
\begin{tabular}{llcccc}
\toprule
Backbone & Method & Pages & Tokens (K) & Requests & Time (min) \\
\midrule
\multirow{3}{*}{GPT 6.1 sol}
 & AutoPresent   & 14.02 & 64.5   & 15.33  & 7.95 \\
 & DeepPresenter & 14.05 & 1410.4 & 94.06  & 14.79 \\
 & TasteSlides   & 19.50 & 458.5  & 45.71  & 43.23 \\
\midrule
\multirow{3}{*}{DeepSeek-V4.1-Flash}
 & AutoPresent   & 13.72 & 105.0  & 15.82  & 6.23 \\
 & DeepPresenter & 14.44 & 5572.2 & 234.14 & 34.69 \\
 & TasteSlides   & 15.06 & 708.2  & 43.60  & 43.71 \\
\bottomrule
\end{tabular}}
\end{table}


\subsection{Case Study}
\label{sec:case}
Fig.~\ref{fig:case} compares the three systems on the same task.
AutoPresent repeats one card template with no imagery after the cover, and on the third page its title breaks mid-word and overlaps the content below.
DeepPresenter varies its structure with definitions and quote cards, but its pages are text- and diagram-only in a dark palette, with small type and large empty areas.
TasteSlides pairs its pages with fitting photographs under one warm editorial palette. Its layouts follow retrieved TasteBank experiences without relying on fixed templates. On the materials page, the prominent ``1849'' card and the timeline beneath it apply guidance on focal hierarchy and timelines.
In short, See keeps the deck consistent, and Remember turns past improvements into layouts that suit each page.
\section{Conclusion}
\label{sec:conclusion}

We presented TasteSlides, a slide generation framework that moves beyond accurate content toward well-designed decks by seeing the whole deck and remembering what worked.
Free-form drafting under an agent harness frees every page from fixed templates while keeping content faithful.
See audits the rendered deck for weaknesses in visual detail, palette coherence, and color variation, and adopts a revision only if it passes deck-wide verification.
Remember distills verified revisions into TasteBank, whose experiences are trusted only once distinct tasks support them, so later decks benefit without updating model weights.
On SlidesGen-Bench, TasteSlides improves Aesthetics by 13.18 to 16.03 points over the stronger baseline across four backbones while maintaining content fidelity, and human and VLM judgments consistently favor its decks.


\section*{LLM Usage Statement}
LLMs were used as backbones for slide generation and revision, while VLMs served as judges for experimental evaluation. OpenAI's ChatGPT assisted with manuscript refinement and grammatical corrections, code development, and debugging. Its use was limited to assisting with and refining author-produced content rather than independently generating scientific contributions. All AI-assisted outputs were reviewed and verified by the authors, who take full responsibility for the final manuscript, experimental results, and scientific conclusions.

{
    \small
    \bibliographystyle{ieeenat_fullname}
    \bibliography{main}
}



\appendix

\section{Additional Method Details}
\label{app:method}

\subsection{Draft Implementation}
\label{app:draft}

\noindent\textbf{Content and design specifications.}
The structured manuscript contains traceable content
units with different preservation requirements.
The Planning Agent assigns these units to individual
slides and establishes a shared design specification,
expressed as reusable CSS variables for typography,
backgrounds, text colors, accents, and visual motifs.

\noindent\textbf{Generation contracts.}
Each slide is generated as an HTML section with
page-specific CSS, supporting grid, flexbox, absolute
positioning, and inline SVG.
The harness enforces three programmatic contracts:

\begin{itemize}
    \item \textbf{HTML contract.}
    Pages must follow the required HTML structure
    and shared design tokens, without scripts,
    remote fonts, or external URLs.

    \item \textbf{Content contract.}
    Required facts, numerical values, protected terms,
    and verbatim quotations must be preserved.

    \item \textbf{Rendering contract.}
    Browser-based checks detect canvas overflow,
    text clipping, overlap, partial occlusion,
    broken images, and font-size violations.
\end{itemize}

Detected violations are returned to the Page Agent
for repair within a bounded number of attempts.

\noindent\textbf{Assembly validation.}
Page-level CSS is parsed and scoped before assembly.
An assembly-invariance check compares isolated and
assembled pages in terms of element geometry, text
line breaks, and computed styles.
Lightweight post-processing addresses insufficient
text contrast and oversaturated backgrounds.
The same generation contracts are applied to
candidate revisions during See.

\subsection{Deck-Level Aesthetic Refinement}
\label{app:see}

\noindent\textbf{Perceptual measurements.}
Let $D=(p_1,\ldots,p_n)$ denote a slide deck and
$x_i$ the rendered image of slide $p_i$.

\emph{Visual Detail.}
Following Rosenholtz et al.~\cite{rosenholtz2007measuring},
we compute subband entropy using oriented filter
responses across multiple scales in CIELAB space:
\begin{equation}
\phi_d(x)=
\sum_{c\in\{L,a,b\}}
\frac{w_c}{SK}
\sum_{s=1}^{S}\sum_{k=1}^{K}
H\left(
\partial_{\theta_k}G_\sigma * x_c^{(s)}
\right),
\label{eq:app_detail}
\end{equation}
where $x_c^{(s)}$ denotes channel $c$ at scale $s$,
and $\partial_{\theta_k}G_\sigma$ is an oriented
derivative-of-Gaussian filter.
We use $S=3$ scales, $K=4$ orientations, and
channel weights $w=(0.84,0.08,0.08)$.

\emph{Palette Coherence.}
Following Cohen-Or et al.~\cite{cohen2006color},
we compute hue-template distance from a
saturation-weighted hue histogram $\omega$:
\begin{equation}
\phi_h(x)=
\min_{T\in\mathcal{T}}\min_{\alpha}
\sum_{h=0}^{359}
\omega(h)\operatorname{dist}(h,T_\alpha),
\label{eq:app_harmony}
\end{equation}
where $\mathcal{T}$ contains eight harmonic templates,
$T_\alpha$ is a template rotated by $\alpha$, and
$\operatorname{dist}$ measures hue-to-template distance.

\emph{Color Variation.}
We characterize slide-level color intensity using
the colorfulness measure of Hasler and
S\"usstrunk~\cite{hasler2003measuring}.
We denote the deck-level color variation score
by $\mathcal{E}_c(D)$.

\noindent\textbf{Aesthetic diagnosis.}
The audit identifies three types of aesthetic issues:

\begin{itemize}
    \item \emph{Insufficient visual detail.}
    A slide is flagged when $\phi_d(x_i)<3.6$.

    \item \emph{Palette inconsistency.}
    Each slide is assigned a binary class
    $\kappa_i=\mathbf{1}[\phi_h(x_i)<5\times10^{-4}]$.
    Slides whose class differs from the deck's
    majority class $\kappa^\star$ are flagged.

    \item \emph{Undesirable color variation.}
    Slides are flagged when a hypothetical adjustment
    of their colorfulness toward the remaining slides
    would improve $\mathcal{E}_c(D)$ beyond $0.15$.
    Candidates are selected greedily, with at most
    four color-variation candidates per round for
    decks containing at least four slides.
\end{itemize}

Flagged slides are prioritized by palette inconsistency,
the number of detected issues, and lower visual detail,
in that order.
We select at most ten slides per round and perform
at most two revision rounds.

\noindent\textbf{Visual review and dynamic audit.}
At the beginning of each round, the Visual Review Agent
receives a numbered deck overview, detailed images of
flagged slides, and their diagnostic feedback.
A single VLM call proposes up to three content-aware
revision options per selected slide.

Before processing each candidate, the harness re-audits
the currently accepted deck to obtain updated diagnostic
feedback $F_i(D)$.
Slides no longer flagged are skipped, while newly
flagged slides outside the initial candidate set are
deferred to the next round.
The Page Agent receives the latest diagnostics,
visual revision options, editable HTML, content
requirements, shared design, and rejection feedback
from previous attempts.

\noindent\textbf{Revision acceptance.}
Let $D'$ be the candidate obtained by replacing
slide $p_i$ in $D$ with its revision $p'_i$.
After rendering the complete candidate deck,
we compute changes in visual detail and color variation:
\begin{align}
\Delta d_j &= \phi_d(x'_j)-\phi_d(x_j),\\
\Delta c &= \mathcal{E}_c(D')-\mathcal{E}_c(D).
\end{align}

A candidate must satisfy at least one improvement
criterion corresponding to its flagged issues:

\begin{itemize}
    \item \textbf{Visual Detail:} $\Delta d_i\geq0.15$.
    \item \textbf{Palette Coherence:} $\kappa'_i=\kappa^\star$.
    \item \textbf{Color Variation:} $\Delta c\geq0.10$.
\end{itemize}

In addition, all deck-wide safeguards must hold:

\begin{itemize}
    \item $\Delta c\geq-0.15$.
    \item $\Delta d_j\geq-0.30$ for every slide $j$.
    \item No slide in the current majority palette
    class leaves that class.
    \item All content, layout, rendering, assembly,
    and export checks pass, with the slide count
    unchanged.
\end{itemize}

Accepted candidates replace the current deck;
otherwise, the deck remains unchanged and rejection
feedback is recorded for subsequent attempts.
These criteria constrain degradation in the monitored
properties rather than guaranteeing improvements
in subjective aesthetic preference.

\subsection{TasteBank Implementation}
\label{app:remember}

\noindent\textbf{Experience representation.}
Each TasteBank entry contains five principal fields:

\begin{itemize}
    \item \textbf{Context:} the applicable content
    situation or design problem.
    \item \textbf{Suggestion:} a concrete, optional
    visual design operation.
    \item \textbf{Tags:} content and design keywords
    for retrieval.
    \item \textbf{Evidence:} final slide images and
    observations linked to source tasks and accepted
    revisions.
    \item \textbf{Status:} the current level of
    evidence support.
\end{itemize}

\noindent\textbf{Experience retrieval.}
TasteBank remains read-only during generation and
revision.
At planning time, entries are ranked by lexical
relevance to the task name, topic, requested style,
and a short source excerpt, without embeddings or
an additional model call.
Up to twelve \emph{trial} or \emph{supported}
experiences are offered to the Planning Agent,
which selects zero to eight entries as optional
guidance for initial generation and drafting repairs.
Task requirements and the shared design specification
take precedence.
The revision editor does not directly receive
TasteBank entries.

\noindent\textbf{Multimodal reflection.}
After task completion, slides with accepted revisions
are ranked by their improvement normalized by the
objective-specific minimum gain.
Up to six slides are selected as reflection highlights.
Reflection is skipped if fewer than three distinct
highlights are available.

A single multimodal call receives the task context,
a final deck overview, highlight images, qualitative
acceptance reasons, descriptions of accepted revisions,
and relevant TasteBank entries.
It does not receive benchmark scores, raw perceptual
measurements, acceptance thresholds, rejected candidates,
or pre-edit images.
The agent extracts contextual design findings and
checks their visual claims against the cited images
and existing experiences.

\noindent\textbf{Experience consolidation and status.}
The reflection agent proposes three memory operations:

\begin{itemize}
    \item \texttt{add}: create an experience for an
    uncovered design mechanism.
    \item \texttt{update}: refine the context or
    guidance of an existing experience.
    \item \texttt{attach\_evidence}: associate new
    evidence with an existing experience.
\end{itemize}

Each reflection produces at most five operations,
including at most two new entries for a non-empty
bank or five for an empty bank.

Experiences begin as \emph{candidates} and become
retrievable as \emph{trial} entries upon satisfying
the required visual self-checks and readiness conditions.
An experience becomes \emph{supported} after accumulating
supporting, trial-ready evidence from at least two
distinct source tasks.
Contradictory evidence may return it to trial.

\noindent\textbf{Validation and versioning.}
Each proposed operation cites one or two reflection
highlights and includes a visual self-check and
readiness flag.
The harness validates page identifiers, image hashes,
existing entry identifiers, update quotas, and
normalized-text duplicates.
Invalid operations are discarded independently.
Accepted operations are committed as immutable
TasteBank versions with parent hashes, source task
identifiers, and evidence histories, supporting
traceability and rollback.

\noindent\textbf{Operating modes.}
TasteBank supports three modes:
\texttt{off}, without retrieval or accumulation;
\texttt{frozen}, with retrieval from a fixed snapshot;
and \texttt{online}, with retrieval from the latest
snapshot and updates after completed tasks.
These modes correspond to the experience-related
configurations in the ablation study.

\section{Additional Experiment Details}
\label{app:experiments}
\subsection{Baseline Adaptation}
\label{app:baselines}

Both baselines were designed for settings that differ from SlidesGen-Bench, where each task provides a one-sentence instruction and long source documents in PDF format, and the output is a complete deck.
We therefore adapt them as little as possible, so that each framework keeps its own design, and run all of them with the same four backbones.

\noindent\textbf{AutoPresent.}
AutoPresent~\cite{ge2025autopresent} generates a slide as \texttt{python-pptx} code that calls SlidesLib, a library of helper functions for adding titles, text, bullet points, and images, setting backgrounds, and generating or searching for images.
It is designed for generating a single slide from a short instruction, so it neither reads long source documents nor plans and assembles a whole deck.
To adapt it to SlidesGen-Bench, we add a document-level pipeline around it.
The pipeline reads the one-sentence task description, extracts the text and images of the source PDF, and asks the backbone to plan a content outline of about 10--15 slides.
AutoPresent then generates the code of each slide separately, and the slides are merged into one presentation.
For visuals, we first use images from the source PDF and call an image generation model only when no suitable source image exists.

\noindent\textbf{DeepPresenter.}
DeepPresenter~\cite{zheng2026deeppresenter} is an agentic framework that researches materials with web search, organizes the content, designs each page, and converts the result into a presentation, using rendered pages to inspect and correct its output.
It is designed for generating presentations from a request together with materials retrieved online.
To adapt it to SlidesGen-Bench, we use the one-sentence task description as the generation instruction and provide the source PDF as an attachment.
We disable web search so that the content comes only from the materials supplied by the dataset, and keep the original implementation for the remaining stages, namely research, content organization, and page design.

\subsection{Additional Main Results}
\label{app:main_results}

\begin{figure*}[t]
  \centering
  \includegraphics[width=\textwidth]{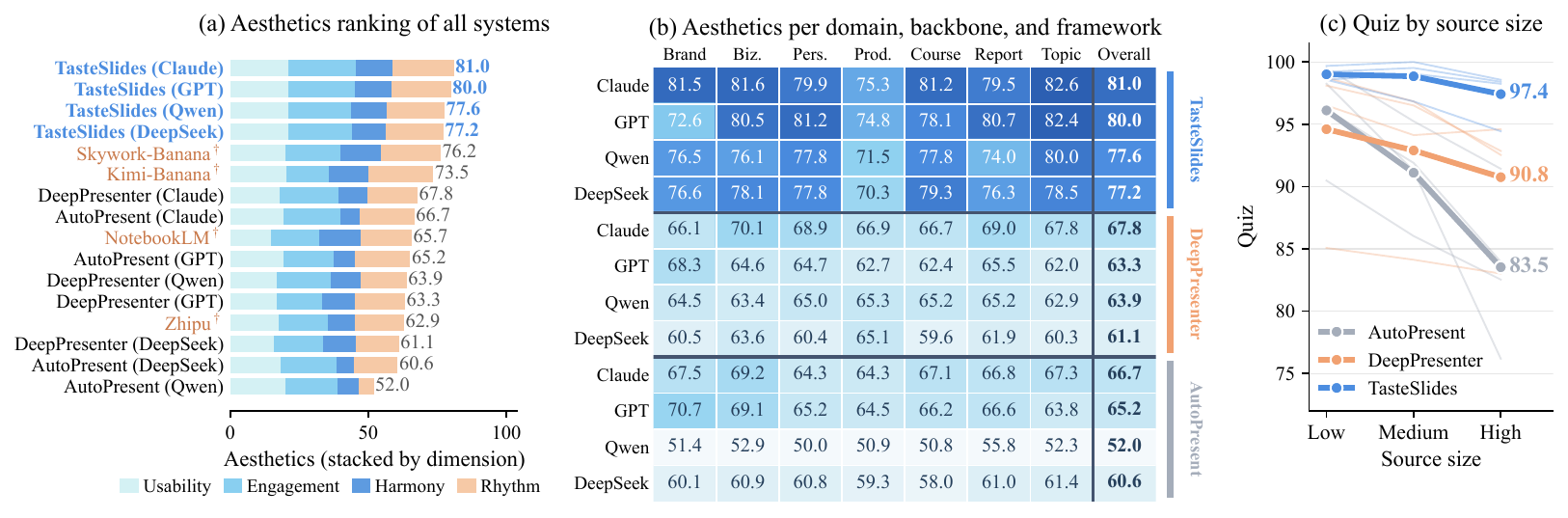}
  \caption{\textbf{Detailed comparison.} (a) All 16 systems ranked by Aesthetics; each bar stacks the four dimensions, each weighted by one quarter, and $^\dagger$ marks commercial systems. (b) Aesthetics of every framework--backbone pair in each domain. (c) Quiz at each source size; thick lines are the mean over backbones and thin lines are individual backbones.}
  \label{fig:suppl_main}
\end{figure*}

Fig.~\ref{fig:suppl_main} complements the main results with the ranking of all 16 systems by Aesthetics (a), Aesthetics in every domain (b), and Quiz under increasing source complexity (c).

\noindent\textbf{Ranking and domains.}
TasteSlides occupies the top four positions in the ranking, and even its weakest backbone (77.16) exceeds the best commercial system, Skywork-Banana (76.17). Across the 28 backbone--domain settings, its gain over the stronger baseline ranges from 1.90 points (GPT 6.1 sol on Brand Promote) to 19.76 points (DeepSeek-V4.1-Flash on Course Preparation), with a mean of 12.67 points.

\noindent\textbf{Source complexity.}
Tab.~\ref{tab:suppl_complexity} breaks down Quiz and Aesthetics by the complexity of the source materials. At low complexity the three frameworks are close in Quiz (94.61 to 99.01 on average), but the baselines lose content as the sources grow: averaged over the backbones, Quiz falls by 12.58 points from low to high complexity for AutoPresent and by 3.85 points for DeepPresenter, and the largest drop is that of AutoPresent with Qwen 3.8 27B (22.06 points, from 98.25 to 76.19). TasteSlides loses only 1.59 points (from 99.01 to 97.42), with drops between 0.32 and 4.13 points across the backbones, so its lead over the stronger baseline in Quiz widens from 2.90 points at low complexity to 6.66 points at high complexity. This does not come at the expense of design quality. The Aesthetics of TasteSlides rises slightly from 78.14 to 80.04, as do those of the baselines on average, and its advantage over the stronger baseline stays between 14.2 and 15.6 points at every complexity level.

\begin{table}[t]
\caption{\textbf{Quiz and Aesthetics by source complexity.} Low, Med, and High denote the complexity level of the task; the last block is the mean over the four backbones.}
\label{tab:suppl_complexity}
\centering
\footnotesize
\setlength{\tabcolsep}{3pt}
\resizebox{\columnwidth}{!}{%
\begin{tabular}{llccc|ccc}
\toprule
 & & \multicolumn{3}{c|}{Quiz} & \multicolumn{3}{c}{Aesthetics} \\
Backbone & Method & Low & Med & High & Low & Med & High \\
\midrule
\multirow{3}{*}{Claude} & AutoPresent & 99.52 & 95.24 & 91.43 & 64.22 & 66.63 & 69.05 \\
 & DeepPresenter & 98.10 & 96.51 & 92.86 & 66.86 & 67.73 & 68.76 \\
\rowcolor{oursblue} & TasteSlides & 99.68 & 100.00 & 98.57 & 79.95 & 80.49 & 82.48 \\
\midrule
\multirow{3}{*}{GPT} & AutoPresent & 90.48 & 86.03 & 82.54 & 63.02 & 65.30 & 67.24 \\
 & DeepPresenter & 85.08 & 84.13 & 83.02 & 63.49 & 62.34 & 63.99 \\
\rowcolor{oursblue} & TasteSlides & 99.21 & 99.52 & 98.41 & 79.90 & 78.13 & 81.96 \\
\midrule
\multirow{3}{*}{Qwen} & AutoPresent & 98.25 & 91.27 & 76.19 & 50.43 & 52.60 & 52.91 \\
 & DeepPresenter & 98.73 & 96.83 & 92.54 & 63.60 & 64.92 & 63.25 \\
\rowcolor{oursblue} & TasteSlides & 98.57 & 96.83 & 94.44 & 77.20 & 78.01 & 77.70 \\
\midrule
\multirow{3}{*}{DeepSeek} & AutoPresent & 96.19 & 91.90 & 83.97 & 60.03 & 60.73 & 61.19 \\
 & DeepPresenter & 96.51 & 94.13 & 94.60 & 61.87 & 59.66 & 61.82 \\
\rowcolor{oursblue} & TasteSlides & 98.57 & 99.05 & 98.25 & 75.51 & 77.99 & 78.02 \\
\midrule
\multirow{3}{*}{Mean} & AutoPresent & 96.11 & 91.11 & 83.53 & 59.43 & 61.32 & 62.60 \\
 & DeepPresenter & 94.61 & 92.90 & 90.76 & 63.96 & 63.66 & 64.46 \\
\rowcolor{oursblue} & TasteSlides & 99.01 & 98.85 & 97.42 & 78.14 & 78.66 & 80.04 \\
\bottomrule
\end{tabular}}
\end{table}

\subsection{Additional Human and VLM Results}
\label{app:human_vlm}

Tab.~\ref{tab:suppl_wtl} reports the full results behind the pairwise preference figure, together with the agreement among the evaluators and between the VLM and the human majority.
Against DeepPresenter, the largest number of ties occurs on layout and hierarchy (6 tasks for the human majority and 5 for the VLM), while the number of losses stays at most 2 on every question.
The VLM and the human majority give the same verdict on about 90\% of the judgments against both baselines.

\noindent\textbf{Human Evaluation and Ethics}. All evaluators voluntarily participated in the study and provided informed consent. They were compensated at rates consistent with local wage standards. The evaluation involved only the assessment of generated slide decks and did not collect personally identifiable or sensitive information. Under applicable institutional guidelines, this type of evaluation does not require formal ethics review.

\begin{table}[t]
\caption{\textbf{Full results on 35 tasks.} The upper block gives the number of tasks that TasteSlides wins, ties, and loses; the lower block reports the reliability of the evaluation over the 245 judgments (35 tasks and 7 questions).}
\label{tab:suppl_wtl}
\centering
\footnotesize
\setlength{\tabcolsep}{3pt}
\resizebox{\columnwidth}{!}{%
\begin{tabular}{lcc|cc}
\toprule
 & \multicolumn{2}{c|}{Human majority} & \multicolumn{2}{c}{Gemini-3.8-Flash} \\
Question & vs AutoPresent & vs DeepPresenter & vs AutoPresent & vs DeepPresenter \\
\midrule
Visual appeal & 33/2/0 & 30/4/1 & 34/1/0 & 29/5/1 \\
Content \& narrative & 34/1/0 & 31/4/0 & 35/0/0 & 31/2/2 \\
Deck coherence & 32/3/0 & 31/3/1 & 34/1/0 & 29/5/1 \\
Layout \& hierarchy & 33/1/1 & 28/6/1 & 34/1/0 & 29/5/1 \\
Distinctiveness & 31/4/0 & 30/3/2 & 34/1/0 & 32/2/1 \\
Image--content fit & 34/1/0 & 32/2/1 & 33/1/1 & 28/5/2 \\
Professional polish & 32/2/1 & 29/4/2 & 34/1/0 & 29/4/2 \\
\midrule
Fleiss' $\kappa$ & 0.76 & 0.73 & \multicolumn{2}{c}{--} \\
Unanimous humans & 94.3\% & 89.0\% & \multicolumn{2}{c}{--} \\
Order-swap consistency & \multicolumn{2}{c|}{--} & 97.6\% & 88.6\% \\
VLM--human agreement & \multicolumn{2}{c|}{--} & 91.8\% & 89.8\% \\
\bottomrule
\end{tabular}}
\end{table}

\subsection{Additional Efficiency Analysis}
\label{app:efficiency}

All statistics cover the 189 tasks of SlidesGen-Bench, and token counts exclude image generation, which does not report tokens.

\noindent\textbf{Token usage and generation time.}
Tab.~\ref{tab:suppl_usage} breaks down the token usage. DeepPresenter spends almost all of its tokens on input, with 261.82M of 266.57M with GPT 6.1 sol and 1,029.83M of 1,053.15M with DeepSeek-V4.1-Flash, which matches its large number of requests per task and suggests that large contexts are passed repeatedly. TasteSlides has a more balanced input and output and a much smaller total.
Across the two backbones, the input of TasteSlides is similar, with DeepSeek-V4.1-Flash only 2.7\% higher, whereas its output is 3.35 times that of GPT 6.1 sol, which raises its total by about 54.5\% while the generation time per task is nearly identical. This difference in output tokens may stem from the output style of the models or from how each API counts tokens, and it should not be read as DeepSeek-V4.1-Flash producing more visible content.

\begin{table}[t]
\caption{\textbf{Token usage and generation time on 189 tasks.} Token counts are totals over all tasks; requests and time are per-task averages.}
\label{tab:suppl_usage}
\centering
\footnotesize
\setlength{\tabcolsep}{3pt}
\resizebox{\columnwidth}{!}{%
\begin{tabular}{llccccc}
\toprule
Backbone & Method & Input (M) & Output (M) & Total (M) & Requests & Time (min) \\
\midrule
\multirow{3}{*}{GPT 6.1 sol}
 & AutoPresent   & 7.66    & 4.53  & 12.19   & 15.33  & 7.95 \\
 & DeepPresenter & 261.82  & 4.75  & 266.57  & 94.06  & 14.79 \\
 & TasteSlides   & 67.37   & 19.28 & 86.66   & 45.71  & 43.23 \\
\midrule
\multirow{3}{*}{DeepSeek-V4.1-Flash}
 & AutoPresent   & 7.03    & 12.82 & 19.85   & 15.82  & 6.23 \\
 & DeepPresenter & 1029.83 & 23.32 & 1053.15 & 234.14 & 34.69 \\
 & TasteSlides   & 69.21   & 64.64 & 133.85  & 43.60  & 43.71 \\
\bottomrule
\end{tabular}}
\end{table}

\noindent\textbf{Usage normalized by the number of pages.}
Since TasteSlides produces more pages per deck than the baselines, Tab.~\ref{tab:suppl_perpage} divides the per-task token usage and time by the average number of pages. The ordering is the same as in the main paper: AutoPresent is the lightest, DeepPresenter consumes the most tokens, and TasteSlides lies in between. Per page, TasteSlides uses 23.4\% of the tokens of DeepPresenter with GPT 6.1 sol and 12.2\% with DeepSeek-V4.1-Flash.

\begin{table}[t]
\caption{\textbf{Resource usage per page.} Per-task averages divided by the average number of pages.}
\label{tab:suppl_perpage}
\centering
\footnotesize
\setlength{\tabcolsep}{4pt}
\begin{tabular}{llcc}
\toprule
Backbone & Method & Tokens/page (K) & Time/page (s) \\
\midrule
\multirow{3}{*}{GPT 6.1 sol}
 & AutoPresent   & 4.60   & 34.0 \\
 & DeepPresenter & 100.37 & 63.1 \\
 & TasteSlides   & 23.52  & 133.0 \\
\midrule
\multirow{3}{*}{DeepSeek-V4.1-Flash}
 & AutoPresent   & 7.65   & 27.2 \\
 & DeepPresenter & 385.89 & 144.1 \\
 & TasteSlides   & 47.03  & 174.1 \\
\bottomrule
\end{tabular}
\end{table}

\end{document}